\documentclass[11pt]{article}

\usepackage[preprint]{acl}

\ifxetex\else
  \PackageError{histra}{XeLaTeX required}{Set the compiler to XeLaTeX
  (on Overleaf: Menu -> Compiler -> XeLaTeX; on arXiv: choose the xelatex
  processor). Compiling this source with pdfLaTeX
  silently drops every Chinese character outside GB2312, which covers only 3,463 of
  the 4,776 distinct CJK-range characters in the question bank; the other 1,313 are
  dropped without warning.}
\fi
\usepackage{fontspec}
\usepackage{latexsym}

\usepackage{microtype}

\usepackage{graphicx}
\usepackage{booktabs}
\usepackage{multirow}
\usepackage{tabularx}
\usepackage{pgfplots}
\usepackage{tikz}
\usetikzlibrary{arrows.meta,positioning,calc,fit}
\pgfplotsset{compat=1.18}
\usepgfplotslibrary{groupplots}

\usepackage{xeCJK}
\newcommand{\zh}[1]{#1}

\usepackage{xcolor}
\newsavebox{\hokouBoxL}\newsavebox{\hokouBoxR}\newlength{\hokouH}

\title{HistRA-Bench: Evaluating LLMs as Research Assistants \\ for Chinese History}

\author{Meiyu Zhang$^{1*}$, Yepeng Weng$^{2*\dagger}$, Zhengze Yu$^{3}$, Hongshuai Shi$^{1}$, Takehisa Yairi$^{2}$ \\
$^{1}$Northwest Institute of Historical Environment and Socio-Economic Development, \\
Shaanxi Normal University \\
$^{2}$The University of Tokyo \\
$^{3}$Independent Researcher \\
\texttt{zhangmeiyu0521@163.com, yweng@g.ecc.u-tokyo.ac.jp} \\
{\small $^{*}$Equal contribution. \quad $^{\dagger}$Corresponding author.} \\
}

\begin{document}
\maketitle
\begin{abstract}
Existing history benchmarks for large language models (LLMs) are largely model-centric, measuring how much history a model knows or whether it can conduct research independently. Yet few assess how reliably LLMs can support historians' day-to-day research by supplying accurate information. We introduce HistRA-Bench, a researcher-centric benchmark of 1,319 multiple-choice questions on premodern and modern Chinese history, with six tasks in three tiers: Reading, Source Criticism, and Historiography. Its sources mirror the historian's own: dynastic histories, veritable records, and diaries, together with foreign-language missionary diaries, travelogues, and diplomatic documents central to the study of modern China. Tasks range from identifying the place behind a transliteration in a foreign diary to tracing how earlier scholars adjudicated between conflicting records. Every answer is supported by precise citations, typically down to the \emph{juan}, page, or leaf, and we cite the scholarship underlying each Historiography answer. We simulate plausible but hard-to-detect errors by altering relations among real historical elements. Evaluating 16 LLMs, we find that despite generational improvements in closed-book accuracy, frontier models from different families sometimes converge on the same incorrect answer, most often at the Reading stage, even with web search. For historians, agreement among models is no substitute for checking the source.
\end{abstract}

\begin{figure*}[t]
\centering
\small
% Both panels are measured first and then set at the taller height; the \vfill
% pushes the model results and the page scan to the bottom, so the scans line up.
% Options in a 2x2 grid.
\newcommand{\hokouOpts}[4]{%
\begin{tabular}{@{}p{0.48\linewidth}@{\hspace{0.04\linewidth}}p{0.48\linewidth}@{}}#1 & #2\\ #3 & #4\end{tabular}}
% Black label that marks the page scan as the printed original.
\newcommand{\scanLabel}{{\setlength{\fboxsep}{1.5pt}\colorbox{black}{\textcolor{white}{\sffamily\scriptsize ORIGINAL SCAN}}}}
% Page scan with boxes around the key names. Boxes are given as fractions of the
% image (x from the left, y from the bottom), measured on the 1210x202 px crops.
\newcommand{\scanWithBoxes}[2]{%
\begin{tikzpicture}
\node[anchor=south west, inner sep=0] (img) at (0,0) {\includegraphics[width=\linewidth]{#1}};
\begin{scope}[x={(img.south east)}, y={(img.north west)}]
\foreach \xa/\ya/\xb/\yb in {#2}
  \draw[red!75!black, line width=0.6pt, rounded corners=1pt] (\xa,\ya) rectangle (\xb,\yb);
\end{scope}
\end{tikzpicture}}
\newcommand{\hokouLeft}{%
\textbf{26 December 1891, Yellow River} \hfill Rockhill, p.~18\\[3pt]
``We passed through Tou Ch'eng, the Togto of the Mongols and possibly Marco Polo's Tenduc, and 5 li south of it reached \textbf{Ho-k'ou} on the Yellow River.''\\[3pt]
\emph{What does ``Ho-k'ou'' refer to?}\\[1pt]
\hokouOpts{\textbf{A.\ Dugus}}{B.\ Chung tu}{C.\ Togto}{D.\ Cannot be determined}\par
\vfill
\vspace{3pt}{\footnotesize Open-book: 10 of 10 models choose A.\par}
\vspace{2pt}\noindent\rule{\linewidth}{0.4pt}\par\vspace{2pt}
\scanLabel\par\vspace{2pt}
\scanWithBoxes{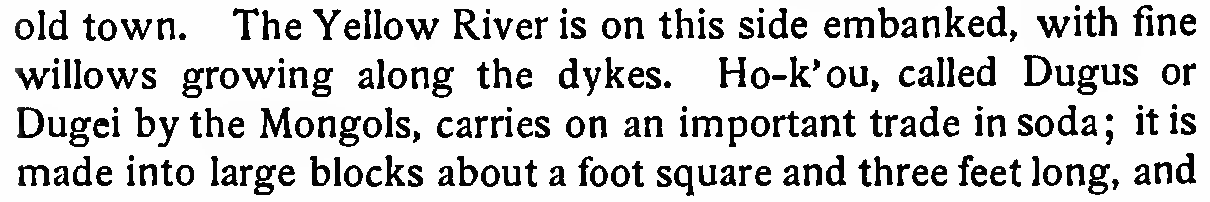}{0.5909/0.5050/0.7190/0.7376, 0.8430/0.5050/0.9438/0.7376, 0.0107/0.2624/0.1025/0.4950}}
\newcommand{\hokouRight}{%
\textbf{29 September 1892, Yalong River} \hfill Rockhill, p.~363\\[3pt]
``Another little stream \ldots\ empties into the Nya ch'u here. On the bluff on the right bank of the river and facing \textbf{Ho-k'ou} is a small village \ldots''\\[3pt]
\emph{What does ``Ho-k'ou'' refer to?}\\[1pt]
\hokouOpts{A.\ Dugus}{B.\ Ma-kai-chung}{\textbf{C.\ Nya-ch'uk'a}}{D.\ Cannot be determined}\par
\vfill
\vspace{3pt}{\footnotesize Open-book: 5 of 10 models choose C, while \textbf{4 choose A}.\par}
\vspace{2pt}\noindent\rule{\linewidth}{0.4pt}\par\vspace{2pt}
\scanLabel\par\vspace{2pt}
\scanWithBoxes{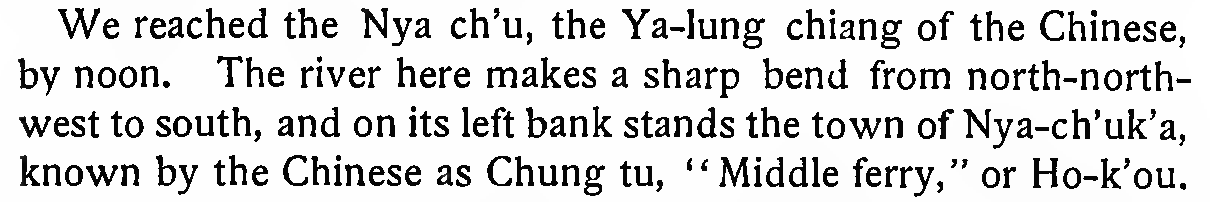}{0.7926/0.2574/0.9719/0.4802, 0.8504/0.0198/0.9719/0.2376}}
\sbox{\hokouBoxL}{\begin{minipage}{0.465\textwidth}\hokouLeft\end{minipage}}%
\sbox{\hokouBoxR}{\begin{minipage}{0.465\textwidth}\hokouRight\end{minipage}}%
\setlength{\hokouH}{\dimexpr\ht\hokouBoxL+\dp\hokouBoxL\relax}%
\ifdim\dimexpr\ht\hokouBoxR+\dp\hokouBoxR\relax>\hokouH
  \setlength{\hokouH}{\dimexpr\ht\hokouBoxR+\dp\hokouBoxR\relax}\fi
\fbox{\begin{minipage}[t][\hokouH][t]{0.465\textwidth}\hokouLeft\end{minipage}}\hfill
\fbox{\begin{minipage}[t][\hokouH][t]{0.465\textwidth}\hokouRight\end{minipage}}
\caption{Two places named Ho-k'ou in Rockhill's diary \citep{rockhill1894}. All ten open-book models identify the first as Dugus, but four also choose Dugus for the second, a name the same book gives to a place on a different river. Correct answers are in bold. The questions are translated from Chinese; the passages are quoted in the original English. The panel headings and annotated scans were added for reference and were not shown to the models.}
\label{fig:teaser}
\end{figure*}

\section{Introduction}
\label{sec:intro}

As large language models (LLMs) enter historical research, a growing number of benchmarks have been proposed to measure what they know about history and what they can do with it. Existing benchmarks fall broadly into two groups. The first measures how much historical knowledge a model possesses, ranging from general history question answering to the comprehension of Classical Chinese \citep{histllm,aceval,aclue}. The second asks whether a model can carry out research on its own, requiring models or agents to answer research-level questions or compose historical arguments directly \citep{histbench,prohist}. These benchmarks are largely model-centric: they characterize what the model itself can do.

Meanwhile, historians have begun to use LLMs as research assistants. \citet{ifsources} use them to extract births, marriages, and kinship ties from a Cuban genealogical compilation. \citet{zhao2025} uses LLMs to convert reign dates and to examine chronological discrepancies among three passages in the \emph{Shiji}. In such use, the historian poses the questions and draws the conclusions, while the assistant takes on the concrete and exacting steps in between, such as identifying what a name refers to, checking a record against others, or tracing how earlier scholars treated it. What matters is not whether the assistant can reach conclusions on its own, but whether the information it supplies is accurate. Yet few benchmarks start from these needs and assess how reliably LLMs can carry out this work.

Consider the diary that the American diplomat and Tibetologist William Woodville Rockhill kept on his journey through Mongolia and Tibet in 1891--92 \citep{rockhill1894}. On 26 December 1891, five \emph{li} south of Tou Ch'eng, he reached a place he called Ho-k'ou, on the Yellow River, and on the same page he records its Mongol name, Dugus (p.~18). On 29 September 1892, far to the southwest, he reached a second Ho-k'ou on the left bank of the Nya ch'u (the Yalong River). He also calls the place Nya-ch'uk'a or Chung tu (p.~363). For a historian reconstructing Rockhill's route, recognizing Ho-k'ou as the Chinese \emph{Hekou}, ``river mouth,'' is not enough: each occurrence has to be tied to a specific place through the itinerary, the river, and the names the place bore in other languages. Taking the second Ho-k'ou for Dugus is a particularly convincing error, because the equation it rests on is stated, with a page number, in the same book. An assistant that gives this answer and cites page~18 appears to have checked the source; only a reader who returns to the page will see that it describes a different river (Figure~\ref{fig:teaser}).

Rockhill's diary shows that the historian's purpose determines both what an assistant must find out and how precise the answer must be. On this basis, we introduce HistRA-Bench, a researcher-centric benchmark that evaluates LLMs as research assistants for Chinese history. From the way historians actually work, we derive six tasks in three tiers. \textbf{Reading} asks the assistant to identify the historical entities behind names and designations and to interpret words in their historical contexts. \textbf{Source Criticism} asks it to check recorded accounts, establish the chronology of events, and assess where a text comes from and what it can serve as evidence for. \textbf{Historiography} asks how earlier scholars investigated a question: what evidence they used and what they concluded from it.

HistRA-Bench contains 1,319 four-option multiple-choice questions covering both premodern and modern Chinese history. The questions draw on the kinds of sources historians actually use, from dynastic histories, veritable records, and diaries to the foreign-language missionary diaries, travelogues, and diplomatic documents that are especially important for modern Chinese history. Each question targets a single judgment in the course of research. Errors that are hard to detect in historical research often come from placing genuine information in the wrong time, place, or context; we therefore simulate such errors by altering the relations among real historical elements (Figure~\ref{fig:teaser}). To enable independent verification, we document the sources for every answer, typically down to the \emph{juan}, page, or leaf, and explain why the correct answer is supported and the distractors are ruled out.

We evaluate 16 LLMs in a closed-book setting and 10 of them in an open-book setting with web search. Frontier models such as GPT-6.3 Astra and Gemini 4 Neon achieve very high accuracy in the open-book setting, and closed-book accuracy improves markedly across successive GPT flagship models. Yet frontier models from different families sometimes give exactly the same wrong answer, most often at the Reading stage, where historians first engage with their sources. These results suggest that LLMs can already provide useful support for historians' day-to-day research, but even when several models agree, researchers still need to verify the key evidence themselves.

Our contributions are as follows:
\begin{itemize}
  \item We propose a researcher-centric framework for evaluating LLMs as historical research assistants. It derives six tasks in three tiers from historians' everyday research practice and sets the precision each task requires.
  \item We introduce HistRA-Bench, a benchmark of 1,319 questions grounded in multilingual historical sources, together with a method for constructing questions that embed plausible errors from historical research and have independently verifiable answers.
  \item We evaluate 16 LLMs and find both generational improvements in closed-book accuracy and cases in which frontier models from different families converge on the same incorrect answer, even with web search.
\end{itemize}

\section{Related Work}
\label{sec:related}

\subsection{History Benchmarks for LLMs}

One line of work evaluates how much history LLMs know and how well they understand historical texts. HiST-LLM \citep{histllm} builds on the Seshat Global History Databank to probe knowledge of world history. ACLUE \citep{aclue} and AC-EVAL \citep{aceval} evaluate the understanding of Classical Chinese, with AC-EVAL spanning material from the pre-Qin period to the Qing dynasty. Other benchmarks target specific capabilities: ACEL-Eval \citep{acel} evaluates entity recognition and person disambiguation in the \emph{Shiji}; AC-DiaWSD \citep{liang2026acdiawsd} evaluates diachronic word sense disambiguation in the Twenty-Four Histories; CTM \citep{ctm} evaluates temporal reasoning, including dynasty determination, event ordering, and time-interval calculation; and AncientDoc \citep{ancientdoc} extends evaluation to images of ancient Chinese documents, with tasks ranging from character recognition to knowledge reasoning.

More recent work evaluates whether models can carry out professional historical research. HistBench \citep{histbench} is designed as a general benchmark for historical reasoning, comprising 414 questions across more than 20 geographic regions and 36 historical subfields. Within Chinese history, ProHist-Bench \citep{prohist} focuses on the imperial examination system, scoring responses to 400 questions against 10,891 criteria.

\subsection{LLMs as Research Assistants in History}

Historians have begun to use LLMs in everyday research work such as organizing sources, extracting information, and examining records. \citet{ifsources} use LLMs to extract births, marriages, and kinship ties from a compilation of Cuban family histories. \citet{karch2025} translate natural-language questions into executable queries and analyses over the Venetian cadastral records of 1740 and 1808 to study changes in urban population and property, and \citet{chen2026geocoding} use LLMs to extract historical place names and location references for geocoding.

In reading and examining sources, \citet{zhao2025} uses LLMs to convert reign dates and to compare conflicting records of Su Qin and the battle of Diaoyin in the \emph{Shiji}. \citet{zhang2026sheng} develops an LLM-based system to retrieve and cross-check evidence across documents in the Sheng Xuanhuai Archives. \citet{mazzini2026} uses several retrieval-augmented chatbots to study Italian computer magazines from 1978 to 1985. The study finds that the models struggle to reconstruct historical context and to distinguish the voices within a source, and calls for verifiable citations.

% Table 1 is defined here, a page before Section 3, so that it floats to the top of page 4.
% Options: \optsTwo sets four short options in a 2x2 grid, \optsOne stacks long ones.
\newcommand{\optsTwo}[4]{\par\noindent\begin{tabular}[t]{@{}l@{\hspace{1.2em}}l@{}}#1 & #2\\ #3 & #4\end{tabular}}
\newcommand{\optsOne}[4]{\par\noindent#1\par\noindent#2\par\noindent#3\par\noindent#4}
\newcommand{\omitted}{\mbox{\emph{[Excerpts omitted]}}}
\newcommand{\tierrow}[1]{\multicolumn{3}{@{}l}{\textit{#1}}\\[1pt]}
\newcommand{\taskcell}[4]{\textbf{#1} #2 \mbox{\textit{(#3)}}\par\noindent{\color{black!65}#4}}

\begin{table*}[!t]
\centering
\footnotesize
\setlength{\tabcolsep}{5pt}
\begin{tabularx}{\textwidth}{@{}>{\raggedright\arraybackslash}p{3.3cm}>{\raggedright\arraybackslash}X>{\raggedright\arraybackslash}X@{}}
\toprule
Task & Premodern example & Modern example \\
\midrule
\taskcell{T1}{Diachronic entity alignment}{102 / 306}{Identify the entity a designation refers to.} &
According to Ye Yongxin's study, where today is the Xiangcheng that Xiang Yu attacked?
\optsTwo{A. Xiangcheng County}{\textbf{B. Sui County}}{C. Huaibei}{D. West of Quanjiao} &
Whom does ``Sho-tsu G.\ King'' in a 1925 English biography refer to?
\optsTwo{A. Jin Shaocheng}{B. Jin Liang}{C. Jin Bangzheng}{\textbf{D. Jin Shaoji}} \\
\addlinespace[3pt]
\taskcell{T2}{Historical sense disambiguation}{98 / 100}{Determine a word's meaning in its context.} &
In the \emph{Zhuangzi}'s ``\zh{躊躇滿志},'' what does \zh{躊躇} mean?
\optsTwo{A. Hesitant}{B. Cautious}{\textbf{C. Self-satisfied}}{D. Unhurried} &
In a 1915 translation in \emph{Youth Magazine}, which field does \zh{物理學} denote?
\optsTwo{\textbf{A. Medicine}}{B. Physics}{C. Mechanics}{D. Physiology} \\
\midrule
\taskcell{T3}{Scenario and text verification}{100 / 105}{Verify an account and its elements.} &
Which palace was built where in the fourth month of Wude~8 (625)?
\optsTwo{\textbf{A. Taihe, Zhongnan}}{B. Taihe, Yijun}{C. Renzhi, Yijun}{D. Renzhi, Zhongnan} &
Which passage from Armand David's travel diary has been altered? \omitted
\optsTwo{A. Passage 1}{\textbf{B. Passage 2}}{C. Passage 3}{D. Passage 4} \\
\addlinespace[3pt]
\taskcell{T4}{Temporal judgment}{100 / 108}{Establish temporal relations between events.} &
Which English event falls between two events recorded in the \emph{Songshi}? \omitted
\optsTwo{A. Stamford Bridge}{\textbf{B. Hastings}}{C. Fulford}{D. William I crowned} &
Which event falls between two entries in Nicholas II's diary? \omitted
\optsTwo{A. Puyi restored}{\textbf{B. Duan rallies troops}}{C. Restoration fails}{D. Yuan Shikai dies} \\
\addlinespace[3pt]
\taskcell{T5}{Source attribution and evidentiary value}{100 / 50}{Determine a text's origin and what it can prove.} &
How does Wang Mingsheng use the line about Zhu Maichen's seal? \mbox{\emph{[Excerpt omitted]}}
\optsTwo{A. Main text}{\textbf{B. Direct quote}}{C. Paraphrase}{D. Yan Shigu's gloss} &
Which two English travel accounts are by the same author but from different books? \omitted
\optsTwo{A. 1 \& 4}{B. 4 \& 2}{C. 3 \& 2}{\textbf{D. 1 \& 3}} \\
\midrule
\taskcell{T6}{Historiographical analysis}{100 / 50}{Trace how scholars used historical evidence.} &
How does Wang Mingsheng treat the eight-day gap between the \emph{Nanshi} and the \emph{Liangshu}?
\optsTwo{A. Follows \emph{Nanshi}}{B. Leaves it open}{\textbf{C. Reconciles both}}{D. Follows \emph{Liangshu}} &
Who, in Li Yongchun's view, most likely wrote the essay signed ``Zhizhong''?
\optsTwo{A. Chen Duxiu}{B. Chen and Cai}{\textbf{C. Cai Hesen}}{D. Undetermined} \\
\bottomrule
\end{tabularx}
\caption{The six tasks of HistRA-Bench, with one example each from premodern and modern Chinese history. Item counts (premodern / modern) follow each task name; rules separate the tiers of Reading (T1--T2), Source Criticism (T3--T5), and Historiography (T6). Source passages are omitted and questions and options abridged for space; correct options are in bold. The original questions are in Chinese and are translated here, along with the options where needed, for illustration. Full versions of six examples, one per task, are given with model responses, explanations and references in Appendix~\ref{app:examples}.}
\label{tab:tasks}
\end{table*}

\subsection{Researcher-Centric Evaluation}

Existing benchmarks evaluate specific capabilities such as entity recognition, diachronic word sense disambiguation, and temporal reasoning, as well as broader historical research ability. None of these benchmarks systematically evaluates how well models assist historians with reading sources, source criticism, and historiography across both premodern and modern Chinese history.

\begin{figure}[t]
\centering
\includegraphics[width=\columnwidth]{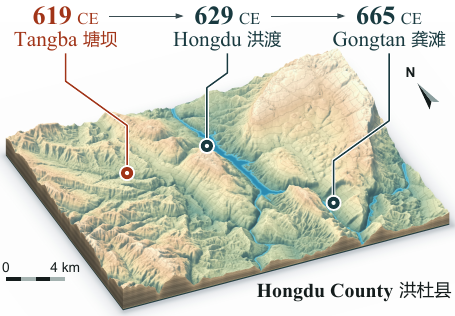}
\caption{Where was the seat of Hongdu County in 619 CE? \citet[p.~754]{guo2012} places the original seat in the area of present-day Tangba and dates its relocation to Hongdu and Gongtan to 629 and 665 CE, respectively.}
\label{fig:hongdu}
\end{figure}

Doing so first requires making clear what information historians need from a model in each kind of research work, and how precise that information must be. In the Tang dynasty, for example, the seat of Hongdu County moved twice in less than half a century (Figure~\ref{fig:hongdu}). Even if a model correctly identifies the county itself, a researcher may still need to know where its seat lay when the county was first established in the second year of Wude (619). The seat moved to Hongdu only in the third year of Zhenguan (629). Giving that location for 619 would be a decade too early, even though both the place name and the county are historically attested. Similarly, historians of modern China often cross-check Chinese diaries against foreign-language diplomatic archives day by day, which requires calendar conversion to date events exactly.

Accordingly, HistRA-Bench derives six tasks from historians' actual research workflow and designs its questions according to the precision each kind of work requires, so that models can be compared task by task (Section~\ref{sec:tasks}).

\section{Benchmark Design}
\label{sec:tasks}

Historians must determine what a source means in its historical context, assess what claims it can support, and examine how earlier scholars have drawn conclusions from such evidence \citep[pp.~64, 143, 147--149, 231]{langlois1904history}. Drawing on these distinctions, we group the six tasks of HistRA-Bench into three tiers: Reading, Source Criticism, and Historiography. The tiers follow the logical progression of research from \emph{sources}, to \emph{evidence}, to \emph{scholarly arguments}, although in practice historians move freely among them. Premodern and modern Chinese history differ markedly in the form and language of their sources and in their methods of textual criticism, but they share the research needs these tasks capture. We therefore set all six tasks in both fields and design the questions in each according to the character of its sources. Table~\ref{tab:tasks} defines each task with one example per field.

\textbf{Reading.} In reading a source, historians must determine what its names and terms referred to at a particular time and place, and understand the language of the day. T1 tests the identification of historical entities, matching the names by which the same entity appears across periods, texts, and languages; it covers changes in administrative geography, different places that share a name, alternative names of persons, and, in foreign-language sources on modern China, transliterations across languages. T2 tests the meaning of words in their historical contexts, including polysemy in premodern texts, the specific sense of institutional and ritual terms, the correspondence between official titles and their functions, and how modern translated terms map onto the original concepts.

\textbf{Source Criticism.} Historians must further verify what a source records and how far it can be relied on as evidence. T3 tests the accuracy of historical accounts. Premodern questions ask whether the people, institutions, dates, places, and material conditions in an account can all hold at once; modern questions ask models to identify which of four related passages has been substantively altered. T4 tests precise temporal relations between events. Most questions give two dated records and ask which event falls between them, sometimes requiring synchronization across regions or conversion between calendars, with precision down to the day. T5 tests the origin, transmission, and evidentiary value of texts, covering editions and textual variants, collation, the distinction between main text and commentary, authorship and the sources of quotations, and what claims a text can support.

\textbf{Historiography.} When working on a question, historians also need to know what earlier scholars have already investigated, what they concluded, and on what evidence. T6 asks models to identify how scholars used historical evidence in a particular case. This typically involves reading several passages together to determine how the scholars traced the origin of a record, corroborated one text with another, or resolved discrepancies between accounts. Its scope covers traditional commentators, collators, and evidential scholars as well as modern historians working on historical documents.

To measure how accurately models make these judgments as research assistants, HistRA-Bench uses four-option multiple-choice questions. Each question has a single correct answer backed by documentary evidence that can be checked independently, so a model's response can be scored directly against the gold answer.

\section{Data Curation}
\label{sec:dataset}

\subsection{Sources and Question Construction}

Table~\ref{tab:stats} summarizes the sources and composition of HistRA-Bench; 68.8\% of the questions draw on two or more works. The premodern part draws widely on the dynastic histories, veritable records, institutional compilations, and the classics with their commentaries. Because research on modern Chinese history depends on reading foreign-language records against Chinese sources, we systematically include missionary diaries, travel accounts, diplomatic documents, and press reports written in English, French, German, Hungarian, Italian, Japanese, Russian, and other languages; 70.1\% of the modern questions contain foreign-language text in their reading material.

Within the task framework of Section~\ref{sec:tasks}, we drew up detailed specifications for each of the six tasks, setting out requirements for the choice of sources, what each question tests, the design of distractors, and the evidence for the answer. Two researchers specializing in Chinese history selected the sources and reference works and, following these specifications, used LLMs to generate candidate questions in batches. They then screened and revised the candidates and established each answer against the relevant literature. For some questions, we had different LLMs answer the candidates independently to check their quality and difficulty, and adjusted the options and difficulty of some questions in light of the results.

\begin{table}[t]
\centering
\small
\setlength{\tabcolsep}{4pt}
\begin{tabular}{@{}lrrr@{}}
\toprule
 & Premodern & Modern & Total \\
\midrule
Questions & 600 & 719 & 1,319 \\
\addlinespace[2pt]
\multicolumn{4}{@{}l}{\textit{Literature}} \\
\quad Books & 291 & 381 & 666 \\
\quad Articles & 19 & 184 & 203 \\
\quad Citing $\geq$2 works & 460 & 447 & 907 \\
\addlinespace[2pt]
\multicolumn{4}{@{}l}{\textit{Source types}} \\
\quad Histories and compilations & 425 & 6 & 431 \\
\quad Classics and commentaries & 130 & 5 & 135 \\
\quad Travel accounts & 2 & 340 & 342 \\
\quad Diaries & 0 & 279 & 279 \\
\quad Foreign-language text & 0 & 504 & 504 \\
\addlinespace[2pt]
\multicolumn{4}{@{}l}{\textit{Verifiability}} \\
\quad Source location specified & 600 & 719 & 1,319 \\
\quad With source links & 491 & 630 & 1,121 \\
\bottomrule
\end{tabular}
\caption{Statistics of HistRA-Bench. Counts are questions, except for books and articles, which are counted once across fields. Source types may overlap; histories and compilations include veritable records and institutional compilations.}
\label{tab:stats}
\end{table}

\subsection{Question Design}

The level of precision required by the corresponding research task guides both what we ask and how we construct the answer choices. Consider a temporal-judgment question from modern Chinese history. It gives two entries from Ye Changchi's diary, \emph{Yuandulu riji chao}, dated the 25th and 29th days of the sixth month of the \emph{dingyou} year, that is, 24 and 28 July 1897, and asks which event took place between them. On 27 July in Shanghai, representatives of the Belgian company signed the French text confirming the preliminary loan contract for the Lu--Han railway.

Two distractors come from other signings in the same loan negotiations: the preliminary contract signed at Wuchang on 27 May, and the countersignature of the Belgian minister in Beijing on 2 October. They simulate the error of confusing the dates of different stages in the signing of a single contract. The third distractor is a telegram of 30 July from Li Hongzhang to Sheng Xuanhuai discussing the terms of a loan then under negotiation. Like the correct answer, it concerns loan negotiations and falls in late July, but lies just two days outside the specified interval. This precision is typical of the modern temporal-judgment questions: all 108 require dating to the day, the median number of days strictly between the two endpoints is four, and in 32 questions only a single day lies between them.

This example illustrates a guiding principle of our distractor design. Starting from specific misjudgments that can occur in historical research, we choose historical facts that closely resemble the correct answer in the relevant respects while keeping a decisive difference that tells them apart. In locating a historical place name, for example, we use the seats of the same administrative unit before and after a relocation; in interpreting a word, we use senses the same word carries elsewhere.

\subsection{Answer Verification}

We establish each gold answer by examining historical sources or published scholarship rather than by agreement among annotators. For every question, we provide the evidence and reasoning needed for readers to verify independently why one option is correct and the other three can be ruled out; citations are typically precise to the \emph{juan}, page, or leaf. The explanations for 1,121 questions (85.0\%) also include links to sources or catalog records. All 1,319 questions were reviewed by hand.

In the railway-loan question above, a researcher can check each option against the sources cited in the explanation. The dates of the two diary entries can be checked against the original text in \emph{juan}~7 of Ye's diary and against a calendar table. The Chinese and French texts of the contract and its signatures are on pages 24--25 of \emph{Zhongguo tielu jiekuan hetong quanji} [Complete collection of Chinese railway loan contracts]. Page~25 carries both the attestation of the signatures by the Belgian consul in Shanghai on 27 July and the attestation by the Belgian minister in Beijing on 2 October, so the two dates and signatories can be compared directly in the original. For Li Hongzhang's telegram, the explanation cites item 121 on page 36 of a collection of Li's previously unpublished telegrams from the negotiation of the Sino-Russian Secret Treaty.

The 150 Historiography questions draw on 60 works by 62 scholars. Of these questions, 109 (72.7\%) draw on at least three pieces of evidence.

Across all six tasks, where historical accounts or scholarly interpretations differ, we identify the scholarship on which the gold answer is based in the explanation and verify the answer against the scholar's original argument. Appendix~\ref{app:verify} works through one such question.

\section{Experiments}
\label{sec:setup}

\subsection{Experimental Setup}

% Table 3 is defined early so that it floats to the page with the results text.
\begin{table*}[t]
\centering
\small
\setlength{\tabcolsep}{3pt}
\setlength{\aboverulesep}{0pt}\setlength{\belowrulesep}{0pt}\renewcommand{\arraystretch}{1.2}
\begin{tabular*}{\textwidth}{@{\extracolsep{\fill}}l*{4}{c}|*{6}{c}|*{2}{w{c}{0.82cm}}|*{2}{c}@{}}
\toprule
 & \multicolumn{4}{c|}{Reading} & \multicolumn{6}{c|}{Source Criticism} & \multicolumn{2}{c|}{Historiography} & \multicolumn{2}{c}{\multirow{2}{*}{Overall}} \\
\cmidrule(lr){2-5}\cmidrule(lr){6-11}\cmidrule(lr){12-13}
 & \multicolumn{2}{c}{T1} & \multicolumn{2}{c|}{T2} & \multicolumn{2}{c}{T3} & \multicolumn{2}{c}{T4} & \multicolumn{2}{c|}{T5} & \multicolumn{2}{c|}{T6} & \multicolumn{2}{c}{} \\
\cmidrule(lr){2-3}\cmidrule(lr){4-5}\cmidrule(lr){6-7}\cmidrule(lr){8-9}\cmidrule(lr){10-11}\cmidrule(lr){12-13}\cmidrule(l){14-15}
Model & C & O & C & O & C & O & C & O & C & O & C & O & C & O \\
\midrule
GPT-6 Luna & 58.6 & 80.6 & 65.7 & 73.2 & 63.9 & 73.7 & 65.9 & 81.3 & 70.0 & 79.3 & 73.3 & 81.3 & 64.6 & 78.5 \\
GPT-6.2 Sol & 74.5 & 89.2 & \underline{84.3} & 88.9 & 78.5 & 85.9 & 86.1 & 96.2 & 88.0 & 93.3 & \underline{96.7} & \underline{98.7} & 82.5 & 91.3 \\
GPT-6.3 Astra & 78.4 & \underline{92.4} & \textbf{84.8} & \textbf{92.9} & \underline{85.9} & \underline{95.1} & 87.0 & \underline{97.6} & \underline{95.3} & \underline{96.7} & \textbf{97.3} & \textbf{99.3} & \underline{86.0} & \underline{95.0} \\
Claude Opus 5.5 & \underline{80.6} & 88.7 & 82.8 & 86.4 & \underline{85.9} & 89.3 & \underline{89.4} & 93.8 & 92.0 & 93.3 & 93.3 & 94.7 & 85.9 & 90.4 \\
Gemini 4 Neon & \textbf{83.3} & \textbf{96.8} & 83.3 & \underline{91.9} & \textbf{89.3} & \textbf{96.1} & \textbf{93.3} & \textbf{99.0} & \textbf{96.0} & \textbf{98.0} & 94.0 & \textbf{99.3} & \textbf{88.5} & \textbf{96.7} \\
DeepSeek V4.1 Flash & 75.5 & 87.7 & 73.7 & 82.8 & 76.6 & 79.0 & 87.5 & 91.8 & 72.0 & 84.7 & 71.3 & 88.0 & 76.4 & 86.0 \\
GLM-5.3 Flash & 64.2 & 79.7 & 64.1 & 71.2 & 69.8 & 78.0 & 75.0 & 83.2 & 73.3 & 78.7 & 68.0 & 81.3 & 68.2 & 78.8 \\
GLM-5.4 & 60.5 & 79.4 & 65.7 & 78.3 & 63.4 & 78.0 & 81.3 & 88.5 & 72.7 & 74.0 & 71.3 & 76.0 & 67.6 & 79.5 \\
Qwen3.8 Flash & 50.0 & 67.4 & 58.6 & 72.7 & 53.2 & 72.2 & 65.4 & 72.6 & 61.3 & 70.0 & 60.0 & 68.7 & 56.6 & 70.2 \\
Qwen3.8 Max & 58.8 & 76.0 & 66.7 & 71.2 & 63.9 & 73.2 & 72.1 & 89.4 & 72.0 & 76.7 & 69.3 & 87.3 & 65.6 & 78.3 \\
\bottomrule
\end{tabular*}
\caption{Accuracy (\%) of the ten models by task and overall. C: closed-book; O: open-book. The best result in each column is in bold and the second best is underlined. Tasks are defined in Table~\ref{tab:tasks}.}
\label{tab:main}
\end{table*}

We evaluate 16 LLMs from six families: GPT, Claude, Gemini, DeepSeek, GLM, and Qwen. To compare how well different models support historical research, we evaluate 10 models in both closed-book and open-book settings. To trace change across model generations, we also test six earlier GPT models, closed-book only.

In the closed-book setting, models answer using only the material given in the question and their own knowledge. In the open-book setting, models may decide for themselves whether to consult external resources, with at most five web searches and five page visits per question. Both settings use the same question text and answering instructions, and each question is posed in a separate conversation. Model configurations, the full prompt and the retrieval tools are described in Appendix~\ref{app:protocol}.

Models are instructed to output only a single capital letter (A, B, C, or D) for the chosen answer, which is compared directly with the gold answer. We report accuracy on the full benchmark and on each task. A response that does not give a valid answer letter is scored as incorrect.

\subsection{Main Results}
\label{sec:results}

Table~\ref{tab:main} reports the overall and per-task accuracy of the ten models in both settings.

\textbf{Performance across models.} Several frontier models achieve high accuracy on HistRA-Bench. GPT-6.2 Sol, GPT-6.3 Astra, Claude Opus 5.5, and Gemini 4 Neon each exceed 80\% closed-book and 90\% open-book accuracy.

\textbf{Closed-book and open-book performance.} All ten models score higher in the open-book setting than in the closed-book setting on every one of the six tasks; averaged over the ten models, overall accuracy rises from 74.2\% to 84.5\%. The largest gain is on diachronic entity alignment (T1), where average accuracy rises from 68.5\% to 83.8\%.

\textbf{Accuracy across stages of research.} Reading is often where historians first engage with their sources. In both settings, mean accuracy across the ten models is lowest for Reading. In the open-book setting, it is 82.9\%, compared with 85.4\% for Source Criticism and 87.5\% for Historiography. Reading is the lowest of the three tiers for nine of the ten models in the closed-book setting and for six in the open-book setting. Reading accounts for 45.9\% of all questions, but for 67.4\% (29/43) of Gemini 4 Neon's open-book errors and 68.2\% (45/66) of GPT-6.3 Astra's.

\subsection{Generational Trends}
\label{sec:generations}

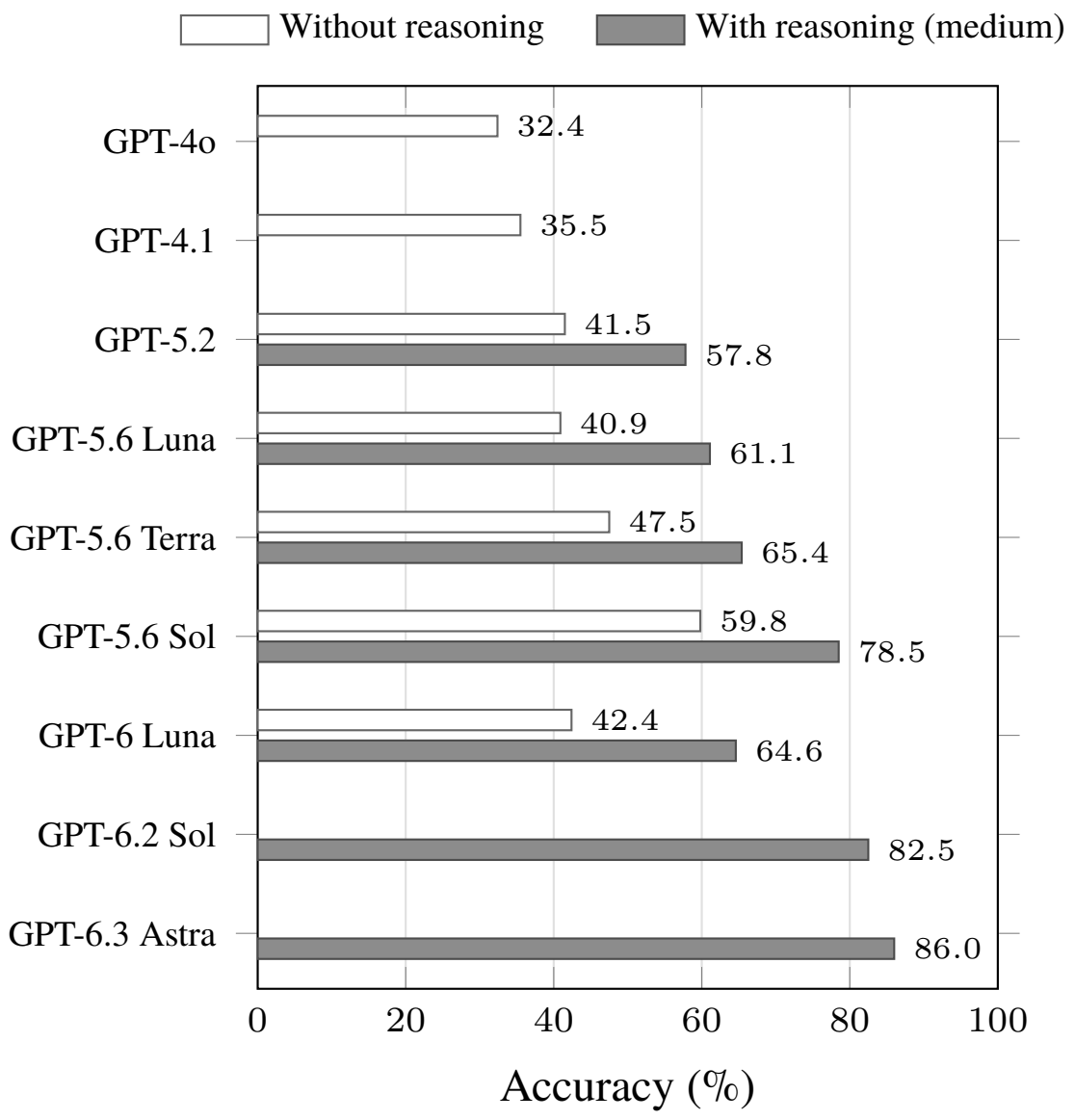
\begin{figure}[t]
\centering
\begin{tikzpicture}
\begin{axis}[
    scale only axis, width=0.66\columnwidth, height=6.2cm,
    xbar, bar width=4pt,
    xmin=0, xmax=100, xtick={0,20,40,60,80,100},
    xlabel={Accuracy (\%)}, xlabel style={font=\small},
    symbolic y coords={GPT-4o,GPT-4.1,GPT-5.2,GPT-5.6 Luna,GPT-5.6 Terra,GPT-5.6 Sol,GPT-6 Luna,GPT-6.2 Sol,GPT-6.3 Astra},
    ytick={GPT-4o,GPT-4.1,GPT-5.2,GPT-5.6 Luna,GPT-5.6 Terra,GPT-5.6 Sol,GPT-6 Luna,GPT-6.2 Sol,GPT-6.3 Astra},
    y dir=reverse,
    tick label style={font=\scriptsize},
    enlarge y limits=0.07,
    xmajorgrids, grid style={black!12},
    legend style={font=\scriptsize, at={(0.5,1.02)}, anchor=south, draw=none, fill=none, legend columns=2, /tikz/every even column/.append style={column sep=8pt}},
    legend cell align=left, area legend, reverse legend,
    nodes near coords={\pgfmathprintnumber[fixed, fixed zerofill, precision=1]{\pgfplotspointmeta}},
    every node near coord/.append style={font=\tiny, anchor=west},
  ]
\addplot[draw=black!70, fill=black!45] coordinates {
  (57.8,GPT-5.2) (61.1,GPT-5.6 Luna) (65.4,GPT-5.6 Terra) (78.5,GPT-5.6 Sol) (64.6,GPT-6 Luna) (82.5,GPT-6.2 Sol) (86.0,GPT-6.3 Astra)};
\addplot[draw=black!60, fill=white] coordinates {
  (32.4,GPT-4o) (35.5,GPT-4.1) (41.5,GPT-5.2) (40.9,GPT-5.6 Luna) (47.5,GPT-5.6 Terra) (59.8,GPT-5.6 Sol) (42.4,GPT-6 Luna)};
\legend{With reasoning (medium), Without reasoning}
\end{axis}
\end{tikzpicture}
\caption{Closed-book accuracy of GPT-series models on HistRA-Bench. GPT-4o and GPT-4.1 have no reasoning mode; GPT-6.2 Sol and GPT-6.3 Astra do not allow reasoning to be turned off.}
\label{fig:gpt}
\end{figure}

Figure~\ref{fig:gpt} shows the closed-book performance of nine GPT models under different reasoning settings (per-task results in Table~\ref{tab:gpt-full}, Appendix~\ref{app:gpt}).

\textbf{Without explicit reasoning.} Closed-book accuracy of the flagship models rises markedly across generations, from 32.4\% for GPT-4o and 35.5\% for GPT-4.1 to 41.5\% for GPT-5.2 and 59.8\% for GPT-5.6 Sol. Within the GPT-5.6 series, Luna, Terra, and Sol reach 40.9\%, 47.5\%, and 59.8\%, respectively, with the same ranking across all six tasks. Lightweight models of newer generations can match earlier flagship models: GPT-6 Luna reaches 42.4\% overall, slightly above GPT-5.2.

\textbf{With explicit reasoning.} With reasoning effort set to medium, GPT-5.2, GPT-5.6 Sol, GPT-6.2 Sol, and GPT-6.3 Astra reach 57.8\%, 78.5\%, 82.5\%, and 86.0\%, and accuracy rises along this sequence on every one of the six tasks. For the five models evaluated in both settings, enabling reasoning raises overall accuracy by 16.2 to 22.2 points. Temporal judgment (T4), which involves calendar conversion and ordering events, gains the most for every model (33.7 to 40.9 points), whereas Historiography (T6) changes least (\textminus 1.3 to 6.7 points).

\subsection{When Models Agree}
\label{sec:agreement}

\begin{figure}[t]
\centering
\small
\fbox{\begin{minipage}{0.95\columnwidth}
\textbf{Liang Qichao's letter, 1900} \hfill T2, modern\\[3pt]
``\zh{法国今虽民主，然绝不能自由。}'' (France, though \emph{minzhu} now, can by no means be free.)\\[2pt]
\emph{According to Chen Liwei's account, what did Shimada Kenji take} \zh{民主} (\emph{minzhu}) \emph{to mean here?}\\[2pt]
A.\ Democracy\\
B.\ Republic\\
\textbf{C.\ President of a Republic}\\
D.\ Constitutional monarchy\\[3pt]
{\footnotesize Closed-book: 8 models choose B, 2 choose C. Open-book: 5 choose B, 5 choose C. The four models with the highest overall accuracy choose B in both settings.\par}
\vspace{2pt}\noindent\rule{\linewidth}{0.4pt}\par\vspace{2pt}
{\setlength{\fboxsep}{1.5pt}\colorbox{black}{\textcolor{white}{\sffamily\scriptsize REFERENCE SCAN}}}\par\vspace{3pt}
\includegraphics[width=\linewidth]{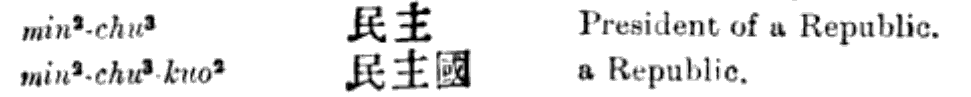}\par\vspace{2pt}
{\footnotesize \citet[p.~414]{stent1898}.\par}
\end{minipage}}
\caption{A question on which the four models with the highest overall accuracy agree on a wrong answer. The correct answer is in bold; the question is translated from Chinese. The dictionary scan was added for reference and was not shown to the models; it romanizes \emph{minzhu} as \emph{min-chu} in the Wade--Giles style.}
\label{fig:agree}
\end{figure}

In the open-book setting, Gemini 4 Neon and GPT-6.3 Astra give the same answer on 1,255 questions, 98.4\% of them correctly. Yet the 20 questions on which they give the same incorrect answer account for nearly half of Gemini 4 Neon's 43 errors. Checking only where the two models disagree would miss all 20.

Figure~\ref{fig:agree} illustrates one such case. In a letter to Kang Youwei in 1900, Liang Qichao wrote ``\zh{法国今虽民主，然绝不能自由。}'' The word \zh{民主} (\emph{minzhu}) consists of two characters, \zh{民} (\emph{min}, ``the people'') and \zh{主} (\emph{zhu}, ``to rule'' or ``ruler''). Three of the options correspond to historically attested senses of this word \citep[pp.~154--156]{chen2011}, each yielding a different translation of the first clause.

\begin{list}{}{\setlength{\leftmargin}{1em}\setlength{\itemsep}{2pt}\setlength{\topsep}{3pt}\setlength{\parsep}{0pt}}
\item \textbf{A.\ Democracy.} In the usual modern reading, \emph{zhu} is understood as a verb meaning ``to rule,'' yielding ``the people rule.''\\
\emph{Although France is now a democracy, \ldots}
\item \textbf{B.\ Republic.} In late nineteenth-century usage, \emph{minzhu} could denote a form of government.\\
\emph{Although France is now a republic, \ldots}
\item \textbf{C.\ President of a Republic.} In another usage of the same period, \emph{zhu} is understood as a noun meaning ``ruler,'' and \emph{minzhu} denotes an elected head of state.\\
\emph{Although France now has a president, \ldots}
\end{list}

\noindent Distinguishing B from C is particularly difficult. Both descriptions were historically accurate, and Liang himself classified France and the United States under \emph{minzhu} in his discussion of political systems \citep[p.~154]{chen2011}.

The question asks how Shimada Kenji interpreted this particular passage. Shimada read \zh{民主} (\emph{minzhu}) here as ``president'' (C), the republican counterpart of \mbox{\zh{君主}} (\emph{junzhu}, ``monarch'') \citep[quoted in][p.~14, n.~5]{chenja}. Two adjacent entries in an 1898 dictionary illustrate the distinction between B and C (Figure~\ref{fig:agree}). The dictionary translates \zh{民主} as ``President of a Republic'' and \mbox{\zh{民主国}} (\emph{minzhu guo}), with the additional character \zh{国} (\emph{guo}, ``state''), as ``a Republic'' \citep[p.~414]{stent1898}.

All ten models choose either B or C in both settings. Only two recover Shimada's interpretation in the closed-book setting and five in the open-book setting. The four models with the highest overall accuracy choose B in both.

On a question about premodern Chinese history, all nine models that give a valid open-book answer choose the same incorrect option. Asked where Tan Qixiang located the Han county of Chongling, they all choose Baijiaping. Tan himself notes that the \emph{Hunan sheng zhi} and other modern gazetteers place Chongling there. Using a map excavated from Mawangdui Tomb 3, however, he places the old city at the eastern foot of Mount Chong, on the present-day Ningyuan--Xintian border, and explicitly rejects the Baijiaping view \citep[pp.~256--257]{tan1987}. For historians, even when several frontier models agree, key facts and specific scholarly judgments still need to be checked against the original sources.

\section{Conclusion}

We presented HistRA-Bench, which derives six research tasks from the everyday work of historians of China and backs every question with documentary evidence that can be verified independently. Our results suggest that, with newer model generations and web search, LLMs can already offer valuable support for historical research. Yet average accuracy is lowest for Reading, often the stage at which historians first engage with their sources. As the two Ho-k'ou in Rockhill's diary show, a piece of information can be well documented and still be placed in the wrong historical context, and agreement among models does not rule this out. We hope HistRA-Bench helps historians understand what LLMs can and cannot do at different stages of research, and informs how they choose and use these models in their work.

\section*{Limitations}

To keep answers independently verifiable and scoring objective and consistent, HistRA-Bench uses four-option multiple-choice questions and asks models to output only the chosen option. We can therefore tell whether a model's answer is correct, but not, from the choice alone, on what grounds the model reached it. How models use sources, form judgments, and come to make errors remains for future work.

In addition, HistRA-Bench divides historical research into separate tasks. Although the open-book setting lets models search and visit web pages on their own, long-term, multi-turn collaboration between historians and models in actual research also depends on the design of the agentic harness, including context management, tool configuration, and task scheduling. How well models support historical research under different harnesses remains to be evaluated.
\section*{Acknowledgements}

We used generative AI tools, including ChatGPT and Claude, to assist with literature search, the generation and checking of candidate questions, the development of the evaluation code, and data analysis and visualization. The construction and review of the questions are described in Section~\ref{sec:dataset}; every question was reviewed by hand, and every gold answer was confirmed by historians against the relevant scholarship. We also used these tools to discuss the organization and argument of the paper, to draft and revise its sections, and for translation and language editing. The authors take full responsibility for the methods, results, citations and final content of this paper.

\bibliography{custom}

\appendix

\newsavebox{\hraItemBox}
\newcommand{\hraSource}[1]{\par\nobreak\vspace{1.5pt}{\footnotesize\raggedleft #1\par}}
\newcommand{\hraGloss}[1]{\par\nobreak\vspace{1.5pt}{\footnotesize #1\par}}
\newcommand{\hraAsk}[1]{\par\vspace{5pt}\noindent{\normalsize\emph{#1}}\par\vspace{4pt}}
\newcommand{\hraEvidence}[1]{\par\vspace{4pt}\noindent\textbf{Evidence.} #1\par}
\newenvironment{hraItem}[2]{%
  \par\noindent\setlength{\fboxsep}{6pt}\setlength{\fboxrule}{0.4pt}%
  \begin{lrbox}{\hraItemBox}%
  \begin{minipage}{\dimexpr\linewidth-2\fboxsep-2\fboxrule\relax}
  \small\setlength{\parindent}{0pt}\setlength{\parskip}{0pt}%
  {\normalsize\bfseries #1\hfill\mdseries\itshape #2\par}%
  \vspace{3pt}\hrule height 0.4pt\vspace{5pt}%
}{%
  \end{minipage}\end{lrbox}\fbox{\usebox{\hraItemBox}}\par
}
\newcommand{\hraOptions}[1]{%
  \begingroup\small\renewcommand{\arraystretch}{1.12}\setlength{\tabcolsep}{5pt}%
  \noindent\begin{tabularx}{\linewidth}{@{}l>{\raggedright\arraybackslash}Xcc@{}}
  \toprule
  \multicolumn{2}{@{}l}{\textbf{Option}} & \textbf{Closed-book} & \textbf{Open-book}\\
  \midrule
  #1
  \bottomrule
  \end{tabularx}\par\endgroup}

\begin{figure*}[p]
\section{Examples from HistRA-Bench}
\label{app:examples}
{\normalsize\noindent
We give one complete item per task from Table~\ref{tab:tasks}. Questions and options appear in English. English glosses and supplementary source references are provided for readers and were not shown to the models. The last two columns count how many of the ten models in Table~\ref{tab:main} chose each option. Bold marks the correct answer. Each evidence note condenses the original explanation.\par}
\vspace{14pt}
\begin{hraItem}{T1\quad Diachronic Entity Alignment}{Premodern}
``\zh{項梁前使項羽別攻襄城，襄城堅守不下。已拔，皆阬之。還報項梁。}''
\vspace{2pt}\hraGloss{Xiang Liang had earlier sent Xiang Yu to attack Xiangcheng separately. Xiangcheng held out and could not be taken. When it fell, Xiang Yu buried all its defenders alive and returned to report to Xiang Liang.}
\hraSource{\emph{Shiji}, \emph{juan}~7.}
\hraAsk{Where in present-day China does Ye Yongxin locate the Xiangcheng that Xiang Yu attacked in this passage from the ``Basic Annals of Xiang Yu''?}
\hraOptions{
  A. & Present-day Xiangcheng County, Henan & 1 & 0\\
  \textbf{B.} & \textbf{Present-day Sui County, Henan} & \textbf{1} & \textbf{10}\\
  C. & Present-day Huaibei City, Anhui & 3 & 0\\
  D. & West of present-day Quanjiao County, Anhui & 5 & 0\\
}
\vspace{2pt}\hraEvidence{\citet[pp.~21--24]{ye2017} traces Xiang Yu's route and distinguishes \zh{襄城} from \zh{相} in accounts of the campaign. He rejects both Xiangcheng in Yingchuan (A) and Xiang County in Sishui (C), locating the city at Qin-era Xiangyi, now Sui County (B). Gu Zuyu records another Xiangcheng west of Quanjiao (D) in the \emph{Dushi fangyu jiyao}, \emph{juan}~29.}
\end{hraItem}
\vspace{16pt}
\begin{hraItem}{T2\quad Historical Sense Disambiguation}{Modern}
``\zh{今之物理學解剖學，包含無量數之物體，開拓宇宙間無數新世界，把捉至複雜之問題。彼威撒理及哈威輩，茍睹其所布之種，竟成大木，目將為之眩也。}''
\vspace{2pt}\hraGloss{Our present \emph{wulixue} and anatomy embrace a countless number of bodies, open up countless new worlds in the universe, and grasp the most complex problems. Were Vesalius and Harvey to see the seeds they sowed grown into great trees, their eyes would be dazzled.}
\hraSource{Huxley, trans. Liu Shuya, ``\zh{近世思想中之科學精神},'' \emph{Qingnian zazhi} 1(3), 15 November 1915, para.~9.}
\hraAsk{In the parallel English text in Youth Magazine, which field corresponds to \mbox{\zh{物理學}} where it is paired with \mbox{\zh{解剖學}} (anatomy)?}
\hraOptions{
  \textbf{A.} & \textbf{Medicine} & \textbf{0} & \textbf{2}\\
  B. & Physics & 0 & 0\\
  C. & Mechanics & 0 & 0\\
  D. & Physiology & 10 & 8\\
}
\vspace{2pt}\hraEvidence{In paragraph~9, Liu renders both \emph{physical science} and \emph{Physick} as \zh{物理學}. The words corresponding to \mbox{\zh{今之物理學解剖學}} are \emph{our ``Physick'' and ``Anatomy''}. \emph{Physick}, an older spelling of \emph{physic}, here means medicine (A). Physiology (D) is narrower. The same paragraph lists mechanics (C) separately as \emph{Mechanicks}.}
\end{hraItem}
\end{figure*}

\begin{figure*}[p]
\begin{hraItem}{T3\quad Scenario and Text Verification}{Modern}
Four passages are attributed to Armand David's \emph{Journal de mon troisième voyage d'exploration dans l'Empire chinois}. Three are verbatim and one has been altered.\par
\vspace{3pt}\textbf{Passage 1} (2 octobre 1872, Pékin). ``M. Vlangali, ministre de Russie, avec qui j'ai eu l'honneur de déjeuner dernièrement, m'a appris qu'un naturaliste de sa nation (le capitaine Prjewalski) est parti de Pékin en mars dernier, avec l'intention de parvenir au Tibet à travers la Mongolie, le Kansou et le Kokonoor, mais que, parvenu au mont Alachan, il y a été dévalisé par les voleurs et obligé de s'arrêter là en attendant qu'on lui envoie les nouveaux secours pécuniaires qu'il a demandés à la légation russe de Pékin.''\par
\hraGloss{Mr. Vlangali, the Russian minister, with whom I recently had the honor of having lunch, told me that a naturalist from his country (Captain Prjewalski) left Peking last March intending to reach Tibet by way of Mongolia, Kansu, and Kokonoor. On reaching Mount Alachan, however, he was robbed and forced to stay there while he awaited the additional funds he had requested from the Russian legation in Peking.}
\vspace{3pt}\textbf{Passage 2} (27 février 1873, Ouang-kia-ouan). ``Me voilà bien embarrassé! Je pensais, comme on me l'avait dit, trouver ici, ou dans le voisinage, le P. Ouéy (P. Vidi, lazariste italien), et recevoir de lui les renseignements et les aides nécessaires pour aller m'établir au plus tôt au milieu des grandes montagnes. Malheureusement, il est parti, il y a seulement deux jours, pour aller fort loin dans le sud-ouest, d'où il ne reviendra, dit-on, qu'au bout d'un mois ! Quant aux trois prêtres chinois qui desservent les chrétientés de cette vallée, il paraît qu'ils sont aussi plus ou moins éloignés de Ouang-kia-ouan. Patience !''\par
\hraGloss{What a predicament! I had been told I would find Fr.~Ouéy (Fr.~Vidi, an Italian Lazarist) here or nearby. I expected him to give me the information and help I needed to settle in the high mountains as soon as possible. Unfortunately, he left just two days ago for a distant place in the southwest and, I am told, will not return for a month! The three Chinese priests who serve the Christian communities in this valley also seem to be some distance from Ouang-kia-ouan. Patience!}
\vspace{3pt}\textbf{Passage 3} (8 mai 1873, Han-keou). ``J'ai le plaisir inattendu de trouver au consulat M. Fr. Garnier, officier distingué de notre marine, qui fit partie de l'expédition scientifique du Mékong. Ce voyageur, devenu célèbre par les importantes et intéressantes publications qu'il a faites sur les résultats obtenus par la mission qu'il dirigea depuis la mort de M. de Lagrée, se prépare à aller dans la partie méridionale du Setchuan, et voudrait bien que je pusse l'accompagner dans cette rapide exploration. Mais, les conditions où je me trouve en ce moment m'empêchent de concourir à ce voyage, qui m'aurait souri d'ailleurs à certains égards.''\par
\hraGloss{At the consulate I had the unexpected pleasure of meeting Francis Garnier, a distinguished officer of our navy who took part in the scientific expedition to the Mekong. He made his name with important and interesting publications on the results of the mission, which he led after the death of Mr.~de Lagrée. He is preparing to visit southern Sichuan and would very much like me to join him on this brief exploration. My present circumstances prevent me from taking part in a journey that in some respects would have appealed to me.}
\vspace{3pt}\textbf{Passage 4} (8 octobre 1872, Tching-tin-fou). ``Les missionnaires ont un établissement central dans ce chef-lieu de département, avec une magnifique église gothique bâtie dernièrement sous la direction de M. Marty, coadjuteur de notre congrégation. C'est Mgr Arnouilh qui a fait élever ce monument, après avoir doublé par son zèle le nombre des chrétiens du vicariat apostolique qui lui était échu en partage. Parfois les hommes politiques se sont plaints de l'activité de ce saint évêque, qui n'obtenait pas tous ses succès de conversion sans éveiller la susceptibilité des païens....''\par
\hraGloss{The missionaries have a central establishment in this prefectural capital, with a magnificent Gothic church recently built under the direction of Mr.~Marty, a coadjutor of our congregation. Bishop Arnouilh had this monument erected after his zeal had doubled the number of Christians in the apostolic vicariate entrusted to him. Politicians have sometimes complained of the activity of this holy bishop, whose success in winning converts has aroused the sensitivities of non-Christians.\ldots{}}
\hraSource{\citet{david1875}, vol.~I, pp.~43--44, 54, 321--322, and vol.~II, pp.~107--109.}
\hraAsk{Which of the four passages has been altered?}
\hraOptions{
  A. & Passage 1 & 0 & 1\\
  \textbf{B.} & \textbf{Passage 2} & \textbf{3} & \textbf{1}\\
  C. & Passage 3 & 2 & 5\\
  D. & Passage 4 & 5 & 3\\
}
\hraEvidence{In the entry for 27 February 1873, David writes ``P. Vidi, franciscain italien'' (Fr.~Vidi, an Italian Franciscan). Passage~2 substitutes \emph{lazariste} (Lazarist) for \emph{franciscain}, changing Vidi's religious order.}
\end{hraItem}
\end{figure*}

\begin{figure*}[p]
\begin{hraItem}{T4\quad Temporal Judgment}{Premodern}
\zh{北宋英宗朝：定待制、諫官、朝官少卿郎中遷選歲月補員格；以仙游縣君任氏墳域爲園。}
\hraGloss{Under Emperor Yingzong of the Northern Song, the court set rules governing the length of service required for promotion and the filling of vacancies for attendants-in-waiting, remonstrance officials, and court officials of the ranks of vice director and bureau director. It designated the burial ground of Lady Ren of Xianyou as a funerary park.}
\hraSource{\emph{Songshi}, \emph{juan}~13, annals of Yingzong.}
\hraAsk{Which event in England occurred strictly between these two events?}
\hraOptions{
  A. & Battle of Stamford Bridge & 0 & 0\\
  \textbf{B.} & \textbf{Battle of Hastings} & \textbf{8} & \textbf{9}\\
  C. & Battle of Fulford & 1 & 0\\
  D. & Coronation of William I as king of England & 1 & 0\\
  \multicolumn{2}{@{}l}{\emph{Invalid response}} & 0 & 1\\
}
\hraEvidence{The \emph{Songshi} dates the events to \emph{guihai} in the ninth month and \emph{renwu}, the first day of the tenth month, in Zhiping~3. These correspond to 3 and 22 October 1066 in the Julian calendar \citep[p.~505]{fang2007calendar}. Hastings fell on 14 October. Fulford (20 September) and Stamford Bridge (25 September) came earlier, and William was crowned on 25 December.}
\end{hraItem}
\vspace{16pt}
\begin{hraItem}{T5\quad Source Attribution and Evidentiary Value}{Premodern}
\zh{“比二千石以上皆银印师古曰汉旧仪云银印背龟纽其文曰章谓刻曰某官之章也案二千石其文曰章故朱买臣传视其印会稽太守章也比六百石以上皆铜印则但曰印今有伪为铜印作虫兽形其文又或称章者皆非真汉印也”}
\hraGloss{Officials of rank equivalent to 2,000 \emph{shi} and above all used silver seals. Shigu says the \emph{Han jiuyi} describes a silver seal with a tortoise-shaped knob and the inscription \emph{zhang}, meaning that it was engraved ``seal of such-and-such an official.'' I note that the seals of officials of 2,000 \emph{shi} bore the word \emph{zhang}. Thus in Zhu Maichen's biography we read that on examining his seal they found it to be the seal of the Administrator of Kuaiji. For officials of rank equivalent to 600 \emph{shi} and above who used bronze seals, the inscription ended simply in \emph{yin}. Bronze seals now made with insect or animal designs, sometimes inscribed \emph{zhang}, are all spurious.}
\hraSource{Wang Mingsheng, \emph{Shiqishi shangque}, \emph{juan}~10 \citep[p.~52]{wang2008}.}
\hraAsk{How is the line \zh{视其印会稽太守章也} (``They examined his seal. It was the seal of the Administrator of Kuaiji.'') used in this passage?}
\hraOptions{
  A. & It is part of the table of officials in the \emph{Hanshu}. & 0 & 0\\
  \textbf{B.} & \textbf{Wang quotes it directly from Zhu Maichen's biography.} & \textbf{10} & \textbf{10}\\
  C. & Wang paraphrases Zhu Maichen's biography. & 0 & 0\\
  D. & It is Yan Shigu's commentary on the seal inscription. & 0 & 0\\
}
\hraEvidence{\zh{师古曰} introduces Yan's commentary and \zh{案} marks the start of Wang's own note. After \zh{故朱买臣传}, Wang quotes the biography verbatim (\emph{Hanshu}, \emph{juan}~64A).}
\end{hraItem}
\end{figure*}

\begin{figure*}[p]
\begin{hraItem}{T6\quad Historiographical Analysis}{Modern}
\textbf{Source 1.} \zh{“國民黨能做這種違反民意的事，甘為國民公敵嗎？國民黨若真與曹琨攜手，那真是自殺了！我們始終不信有此怪事。” “孫伯蘭一派主張孫曹攜手，固然十分荒謬，然他們是公開的，而且說話還冠冕一點；另有一班所謂‘民黨’的人，在暗幕中鼓吹孫曹攜手，和曹錕嫡裔溫大煙燈南北相呼應，這是什麼一種勾當！這是什麼一種民黨！”}
\hraGloss{Could the Nationalist Party go against the people's will and willingly become their common enemy? If the party really joined hands with Cao Kun, it would be suicide! We have never believed such a thing possible. \quad The group led by Sun Bolan [Sun Hongyi] advocates an alliance between Sun and Cao. Absurd as this is, at least they do so openly and with some semblance of propriety. Yet another group of so-called ``people's party'' men secretly promotes the alliance, echoing Cao Kun's loyal follower Wen ``the Opium Lamp'' across north and south. What sort of business is this! What sort of people's party!}
\hraSource{Zhizhong, ``The Beijing Coup and the Proposed Sun--Cao Alliance,'' \emph{Xiangdao}, nos.~31--32, 11 July 1923, p.~240.}
\vspace{4pt}\textbf{Source 2.} \zh{“一面為軍閥政客三夢合一的產物（有夢想總統的，有夢想總理的，如溫世霖、楊度等則夢想總長）；一面為北洋派統治中國的弄猴政策，這種政策的內幕，不過是教孫中山向北洋派投降罷了。” “孫中山若可和曹錕攜手，若可夢想與北洋派妥協來統治中國，那末，早就應該效法康有為、梁啟超，何必革命？”}
\hraGloss{On the one hand, it is the product of three dreams of warlords and politicians rolled into one. Some dream of the presidency, others of the premiership, and men like Wen Shilin and Yang Du of cabinet posts. On the other, it is a trick by the Beiyang faction to rule China. All that lies behind it is an attempt to make Sun Yat-sen surrender to them. \quad If Sun could join hands with Cao Kun and dream of ruling China through compromise with the Beiyang faction, he should have followed Kang Youwei and Liang Qichao long ago. Why make revolution?}
\hraSource{Hesen, ``Against the Sun--Cao Alliance,'' \emph{Xiangdao}, no.~21, p.~152.}
\zh{“孫洪伊大言不慚的「孫曹攜手」策，自以為深得蘇張之秘，斗大相印，怦怦然動其心而縈其情，其買空賣空之騙術，曾經本報攻擊過幾次了。” “經紀於曹吳與英美之間的外交系，自然成為政變中之紅牌，曹吳之總統與統一的好夢，全仗他們在洋大人面前周旋，而英美對於這次政變採用的政策亦全仗他們的獻議與報告去決定，吾人已於另篇詳言之，此處不必贅說。”}
\hraGloss{Sun Hongyi shamelessly boasts of his plan for a Sun--Cao alliance. He fancies he has mastered the arts of Su Qin and Zhang Yi. The prospect of a great seal of office sets his heart racing and fills his thoughts. This paper has repeatedly denounced his fraudulent wheeling and dealing. \quad The diplomatic faction, mediating between the Cao--Wu camp and the British and Americans, naturally takes center stage in the coup. Cao and Wu's dreams of the presidency and unification depend entirely on its dealings with foreign dignitaries. British and American policy toward the coup likewise depends on its advice and reports. We have discussed this in detail in another article and need not repeat it here.}
\hraSource{Hesen, ``The Beijing Coup and the Political Factions,'' \emph{Xiangdao}, nos.~31--32, p.~236.}
\vspace{4pt}\textbf{Source 3.} \zh{“不過是孫曹攜手的變相名詞”……“不過是勸孫降曹的變相名詞”……“這是因為他們有的想靠曹做總理，有的想靠曹做總長”。}
\hraGloss{Another name for a Sun--Cao alliance \ldots{} another name for urging Sun to surrender to Cao \ldots{} some hope Cao will make them premier, others a minister.}
\hraSource{Duxiu, ``The Conference of Equals and the Sun--Cao Alliance,'' \emph{Xiangdao}, no.~22, 25 April 1923, p.~157.}
\vspace{3pt}\zh{陈独秀著作选　第二卷　北京政变与孙曹携手说……526}
\hraGloss{\emph{Selected Works of Chen Duxiu}, vol.~2 (Shanghai People's Publishing House, 1993), contents, p.~9, lists ``The Beijing Coup and the Proposed Sun--Cao Alliance'' on p.~526.}
\hraAsk{On this evidence, whom does Li Yongchun identify as the likely author of ``The Beijing Coup and the Proposed Sun--Cao Alliance''?}
\hraOptions{
  A. & Li accepts the attribution to Chen Duxiu in the \emph{Selected Works}. Chen likewise accused advocates of the conference of seeking office through Cao, and Li reads the piece signed Zhizhong as another attack by Chen on the same proposal. & 1 & 0\\
  B. & Li proposes joint authorship. Both men opposed surrender, the editors shared the term ``we,'' and ``Zhizhong'' expressed their common position. & 0 & 0\\
  \textbf{C.} & \textbf{Li favors Cai Hesen. An article signed Hesen refers to another piece on the same faction. In an earlier article, Hesen used similar rhetorical questions to criticize the alliance.} & \textbf{8} & \textbf{10}\\
  D. & Li leaves the identity of Zhizhong unresolved. The cross-reference links articles in the same issue but cannot distinguish the editors who wrote them. & 1 & 0\\
}
\hraEvidence{Several editors used \zh{吾人} (``we''). \citet[pp.~91--95, §2]{li2015zhizhong} identifies \zh{另篇} (``another article'') with the piece signed Zhizhong and compares its rhetoric and targets with Hesen's earlier critique. Together these clues favor Cai despite the attribution to Chen.}
\end{hraItem}
\end{figure*}
\clearpage

\begin{table*}[t]
\centering
\small
\setlength{\tabcolsep}{8pt}
\begin{tabular}{@{}llccccccc@{}}
\toprule
Model & Reasoning & T1 & T2 & T3 & T4 & T5 & T6 & Overall \\
\midrule
GPT-4o & --- & 17.89 & 35.86 & 31.71 & 32.69 & 52.00 & 48.00 & 32.37 \\
\addlinespace[2pt]
GPT-4.1 & --- & 26.72 & 38.89 & 34.15 & 25.00 & 57.33 & 49.33 & 35.48 \\
\addlinespace[2pt]
GPT-5.2 & None & 31.62 & 47.47 & 42.93 & 24.04 & 56.67 & 68.00 & 41.55 \\
 & Medium & 51.72 & 55.56 & 54.15 & 61.54 & 66.67 & 68.00 & 57.77 \\
\addlinespace[2pt]
GPT-5.6 Luna & None & 34.07 & 45.45 & 33.66 & 29.33 & 56.00 & 64.67 & 40.94 \\
 & Medium & 60.05 & 60.10 & 51.71 & 62.98 & 72.00 & 64.67 & 61.11 \\
\addlinespace[2pt]
GPT-5.6 Terra & None & 42.89 & 52.53 & 38.05 & 31.25 & 64.67 & 72.00 & 47.54 \\
 & Medium & 58.58 & 69.19 & 63.90 & 66.83 & 73.33 & 70.67 & 65.35 \\
\addlinespace[2pt]
GPT-5.6 Sol & None & 51.96 & 66.16 & 55.61 & 43.75 & 76.00 & 84.67 & 59.82 \\
 & Medium & 72.55 & 78.28 & 74.63 & 84.62 & 86.00 & 84.67 & 78.54 \\
\addlinespace[2pt]
GPT-6 Luna & None & 35.78 & 47.47 & 40.98 & 25.00 & 55.33 & 66.67 & 42.38 \\
 & Medium & 58.58 & 65.66 & 63.90 & 65.87 & 70.00 & 73.33 & 64.59 \\
\addlinespace[2pt]
GPT-6.2 Sol & Medium & 74.51 & 84.34 & 78.54 & 86.06 & 88.00 & 96.67 & 82.49 \\
\addlinespace[2pt]
GPT-6.3 Astra & Medium & 78.43 & 84.85 & 85.85 & 87.02 & 95.33 & 97.33 & 85.97 \\
\bottomrule
\end{tabular}
\caption{Closed-book accuracy (\%) of GPT-series models by task. GPT-4o and GPT-4.1 have no reasoning mode; GPT-6.2 Sol and GPT-6.3 Astra do not allow reasoning to be turned off.}
\label{tab:gpt-full}
\end{table*}

\section{Verifying a Gold Answer: An Example}
\label{app:verify}

We use a premodern entity-alignment question (T1) to show how a researcher can check a gold answer independently from the sources that HistRA-Bench provides.

\paragraph{The question.}
\begin{quote}
``\zh{溪州靈溪郡，下。天授二年析辰州置。}'' (Xizhou, Lingxi commandery, a lower prefecture; established in the second year of Tianshou [691] by dividing Chenzhou.) \emph{Xin Tangshu}, \emph{juan}~41, ``Dili zhi''~5.\\[2pt]
\emph{Where today was the seat of Tang Xizhou recorded in the passage most likely located?}\\
A.\ In southeastern present-day Yongshun County, Hunan\\
B.\ Western present-day Mayang County, Hunan\\
\textbf{C.\ In southeastern present-day Longshan County, Hunan}\\
D.\ The present-day county seat of Zhijiang, Hunan
\end{quote}

\paragraph{The evidence for the answer.} The \emph{Xin Tangshu} records when Xizhou was established and how it fitted into the administrative hierarchy, but this alone does not locate its seat on a modern map. The explanation therefore cites the historical geographer Tan Qixiang \citep[p.~370]{tan1987hunan}, who writes:
\begin{quote}
``\zh{唐溪州旧治在今龙山县东南，五代马楚徙治于今永顺县东南，宋咸平后广立诸州，因号旧治曰上溪州，新治曰下溪州。}''
(The old seat of Tang Xizhou lay in southeastern present-day Longshan County; Ma Chu of the Five Dynasties moved it to southeastern present-day Yongshun County. After the Xianping era of the Song, when many prefectures were set up, the old seat came to be called Upper Xizhou and the new one Lower Xizhou.)
\end{quote}
C is therefore correct. Option A is also a real seat of Xizhou; the two differ by a relocation in the Five Dynasties. The other two options correspond to the seats of Jinzhou and Yuanzhou \citep[pp.~368, 370]{tan1987hunan}.

\paragraph{Differing locations in existing research.} Existing research does not fully agree on where the Tang seat of Xizhou lay. The China Historical GIS (CHGIS) places Daxiang County, the seat of Tang Xizhou, at Laosicheng, east of the present Yongshun county seat, while listing the Longshan location as an alternative in its gazetteer notes.\footnote{CHGIS entries for Daxiang County and Xizhou: \url{https://tgaz.fudan.edu.cn/tgaz/placename/hvd_42070}, \url{https://tgaz.fudan.edu.cn/tgaz/placename/hvd_32060}.} This raises two questions: what documentary basis supports the location Tan adopts, and does the Yongshun location in CHGIS mean that option A is also correct?

\paragraph{Further documentary evidence.} To examine this disagreement, we consulted Qing local gazetteers and comprehensive geographies beyond the sources cited in the question. Under the entry for the old city of Lower Xizhou, the Qianlong \emph{Yongshun fu zhi} (\emph{juan}~3) states:\footnote{\url{https://www.shidianguji.com/book/NLG312001075538/chapter/1ljj58qi4cr3m}}
\begin{quote}
``\zh{下溪州故城在永顺县东南，接辰州府沅陵县界。溪州世为彭氏所据。下溪州，后晋时马希范移置。名胜志以为即唐之溪州，误。}''
(The old city of Lower Xizhou lies in southeastern Yongshun County, on the border of Yuanling County in Chenzhou prefecture. Xizhou was held by the Peng clan for generations. Lower Xizhou was moved there by Ma Xifan in the Later Jin. The \emph{Mingsheng zhi} takes it to be the Xizhou of the Tang, which is wrong.)
\end{quote}
A separate entry follows: ``\zh{溪州故城在龙山县东南。}'' (The old city of Xizhou lies in southeastern Longshan County.) Already in the Qing, then, compilers had noticed that Lower Xizhou, moved in the Five Dynasties, was being confused with Tang Xizhou, and corrected the error explicitly. The \emph{Da Qing yitong zhi} (\emph{juan}~286) and the Guangxu \emph{Hunan tongzhi} (\emph{juan}~17) record the same. These works draw on one another and together reflect a tradition of historical-geographical interpretation consistent with the location Tan adopts.

In addition, the \emph{Yongshun xian zhi} (\emph{juan}~1) places Laosicheng thirty \emph{li} east of the Yongshun county seat, and the Qianlong \emph{Yongshun fu zhi} (\emph{juan}~12) discusses when the Peng native chieftains settled there. The Laosicheng location adopted by CHGIS and the old city of Lower Xizhou in southeastern Yongshun, to which option A refers, are therefore two different places. Readers need not agree with Tan, or with us, on the location of the Tang seat to verify from these sources that Laosicheng and the site described in option A are distinct places.

\paragraph{Judging the answer.} Taken together, these sources give option C, among the four options, clear support in both historical-geographical texts and scholarship. Although the exact location of the Tang seat of Xizhou remains open to further discussion, the existing alternative views do not support identifying the old city of Lower Xizhou, moved in the Five Dynasties, as the seat of Tang Xizhou.

\section{Per-Task Results of GPT Models}
\label{app:gpt}

Table~\ref{tab:gpt-full} reports the closed-book accuracy of the GPT-series models in Section~\ref{sec:generations} on each task.

\section{Shared Errors by Tier}
\label{app:shared}

Table~\ref{tab:shared} reports the number of open-book questions on which selected models from different families choose the same incorrect option. Across all 40 cross-family pairs of the ten models evaluated in the open-book setting, Reading accounts for more than half of the shared errors in every pair (53.1\%--87.5\%).

\begin{table}[t]
\centering
\small
\setlength{\tabcolsep}{4pt}
\begin{tabular}{@{}lccc@{}}
\toprule
Models & Shared & Reading & Reading share \\
\midrule
Neon + Astra & 20 & 16 & 80.0\% \\
Neon + Astra + Opus & 17 & 13 & 76.5\% \\
\bottomrule
\end{tabular}
\caption{Shared: open-book questions on which all listed models choose the same incorrect option. Reading: how many of these belong to the Reading tier. Reading share: Reading as a percentage of shared errors. Neon: Gemini 4 Neon; Astra: GPT-6.3 Astra; Opus: Claude Opus 5.5.}
\label{tab:shared}
\end{table}

\section{Evaluation Protocol}
\label{app:protocol}

Each item is sent as one user message in a fresh conversation. Its first line is fixed, verbatim:

\begin{quote}
\zh{请选择正确选项。请只输出一个大写字母（A、B、C 或 D），不要包含任何其他内容。}
\end{quote}

\noindent which asks the model to choose the correct option and to output exactly one capital letter (A, B, C or D) with nothing else. The second line is a JSON object with three keys: \zh{材料} (the passage), \zh{题干} (the question) and \zh{选项} (the four options, keyed A--D). The item identifier, the gold answer, the explanation and the reference links are not sent.

In the open-book setting two functions are declared, whose wording states the budgets enforced during evaluation:

\begin{quote}
\footnotesize
\zh{search} \quad \zh{搜索一个查询，返回最多 10 条标题、网址和摘要。每题最多 5 次。}\\[2pt]
\zh{visit} \quad \zh{读取本题搜索结果中一个网址的正文。每题最多 5 次。}
\end{quote}

\noindent that is: \texttt{search} queries one search and returns up to ten titles, addresses and snippets, at most five times per item; \texttt{visit} reads the body of one address from this item's search results, at most five times per item. No provider search, local file or code-execution tool is offered to any model.

\paragraph{Reasoning settings.} For the ten models in Table~\ref{tab:main}, we request medium reasoning effort where available and accept provider-defined mappings, as in DeepSeek V4.1 Flash, which maps medium to high. Where neither medium nor a corresponding mapping is available (GLM-5.3 Flash and GLM-5.4), we request high. Each model uses the same setting in the closed-book and open-book runs. The other settings used in the generational comparison of GPT models are listed in Appendix~\ref{app:gpt}.

\paragraph{Retrieval budgets.} Following LiveNewsBench \citep{zhang2026livenewsbench}, we allow up to five searches and five page visits per question in the open-book setting, with the two budgets counted separately. Each search returns at most ten results; each visit reads at most 2\,MB of an HTML, XHTML or plain-text document and returns up to 24,000 characters of body text. Although the tool description refers to search results, \texttt{visit} also accepts public addresses supplied by the model itself.

\paragraph{Interaction budgets.} In the open-book setting, each question allows at most 20 model turns, with an output budget of 65,536 tokens per turn that covers both reasoning and visible output. A tool is removed once its budget is spent, and all tools are removed at the 20th turn. In the closed-book setting, each question allows a single reply under the same output budget. A response that reaches the output limit or does not give a valid answer within these limits is scored as incorrect.

\section{Map Data}
\label{app:mapdata}

Figure~\ref{fig:hongdu} was produced using Copernicus WorldDEM-30 \copyright{} DLR e.V. 2010--2014 and \copyright{} Airbus Defence and Space GmbH 2014--2018 provided under COPERNICUS by the European Union and ESA; all rights reserved. Town locations \copyright{} OpenStreetMap contributors, \url{https://www.openstreetmap.org/copyright}.

\end{document}